\documentclass[runningheads]{llncs}
\usepackage[T1]{fontenc}
\usepackage{newtxtext}       % 
\usepackage[varvw]{newtxmath}       % selects Times Roman as basic font
\usepackage{enumitem}
\usepackage{booktabs}

\usepackage{graphicx}
\usepackage{caption}
\usepackage{multirow, makecell}
\usepackage{verbatim}
\usepackage{array}

\begin{document}
\title{QMMR: Quantum-Inspired Redundancy Control for Retrieval-Augmented Generation}

\author{Mónica Sánchez-Bellido\inst{1}\orcidID{0009-0003-6307-2204} \and
Juan Pablo Consuegra-Ayala\inst{1}\orcidID{0000-0003-2009-393X} \and
Rafael Muñoz\inst{1}\orcidID{0000-0001-8127-9012} \and Elena Lloret\inst{1}\orcidID{0000-0002-2926-294X}}
\authorrunning{M. Sánchez-Bellido et al.}
\institute{GPLSI research group, University of Alicante, Ctra. San Vicente s/n, 03690, San Vicente del Raspeig, Alicante, Spain}

\maketitle              % typeset the header of the contribution
\begin{abstract}
Retrieval-Augmented Generation has rapidly emerged as a cornerstone for grounding Large Language Models (LLMs) in domain-specific knowledge. In this context, query-focused retrieval over related documents requires selecting content that is both relevant to a user query and minimally redundant, so that a bounded context window is not spent on near-duplicates. This paper investigates whether quantum and quantum-inspired reranking mechanisms can improve this relevance--redundancy trade-off, and at what computational cost. 
We frame our approach within a query-focused, multi-document summarisation task and propose a retrieve-then-rerank pipeline that retrieves candidate passages and reranks them using four alternatives: 1) a BGE-based baseline without explicit redundancy control; 2) Classical MMR; 3) QMMR-pure, which estimates similarities with a SWAP test; and 4) QMMR-inspired, which represents the selected set as a density matrix. The selected passages are then used either directly, as an extractive summary, or as context for an LLM to generate an abstractive summary. Experiments across six summarisation datasets covering biomedical, news, scientific, and opinion domains show that all redundancy-aware strategies reduce semantic redundancy with respect to the relevance-only baseline, by up to 35.9\% in the extractive setting and up to 46.5\% in the abstractive one, at the cost of a moderate drop in BERTScore. QMMR-pure yields the lowest redundancy and the best quality--redundancy balance on the news datasets in the extractive setting, whereas Classical MMR loses the least quality in most settings and offers the best balance in most abstractive ones. Redundancy-aware reranking is most beneficial in extractive settings, while LLM generation naturally mitigates redundancy in short abstractive summaries.

\end{abstract}
\section{Introduction}
Retrieval-Augmented Generation (RAG) has rapidly become a cornerstone for grounding Large Language Models (LLMs) in domain-specific knowledge~\cite{lewis2021retrievalaugmentedgenerationknowledgeintensivenlp,gao2024retrievalaugmentedgenerationlargelanguage}. In a RAG system, a retrieval component selects a small set of passages from a large collection and places them in the context window of a generative model, which then produces the final output. The quality of what the retriever hands over therefore bounds the quality of what the generator can produce, which puts pressure on classical retrieval concerns such as ranking, novelty, and diversity~\cite{clarke2008novelty,santos2015diversification}. This is particularly visible in query-focused multi-document settings, where condensing large document collections into compact and informative outputs helps users identify salient facts quickly, compare sources efficiently, and reduce the cost of reading~\cite{ZHANG2026131928,mishra2014text}.

The task remains challenging when the evidence needed to satisfy a query is spread across multiple, topically related documents, i.e., multi-document summarisation~\cite{efosa2025multi}. The difficulty here is not limited to selecting important content: modern systems are increasingly expected to satisfy several quality criteria simultaneously, including relevance to a user need, coverage of diverse aspects, coherence, factual consistency, and low redundancy~\cite{yao2017recent,nguyen2024comparative}. Redundancy is especially costly in a retrieval-augmented pipeline: documents retrieved for the same query tend to repeat the same facts, so a ranking optimised for relevance alone spends a bounded context window on near-duplicates, displacing complementary evidence and degrading what the generator can produce~\cite{liu2023lostmiddlelanguagemodels}. Balancing the inclusion of central information with the avoidance of repeated or semantically overlapping content is thus a retrieval problem before it becomes a generation problem. Moreover, as the amount of information load increases and the input to retrieval-augmented systems becomes longer and longer, new computation paradigms are needed to ensure that these systems remain scalable, efficient, and capable of preserving the most distinct relevant information without significant loss in accuracy or coherence.

In this context, quantum computing offers an appealing perspective for information retrieval~\cite{nausheen2025quantum,guarasci2022quantum,bal2025review}. The connection is not new: van Rijsbergen~\cite{vanRijsbergen2004} proposed Hilbert spaces as a natural framework for representing documents and queries, and quantum probability has since been used to model interference between ranked documents~\cite{zucconUsingQuantumProbability2010}. This is particularly attractive for the redundancy term of classical Maximal Marginal Relevance (MMR) (Section~\ref{sec:related-work}), which recomputes full-dimensional pairwise similarities and scores each candidate only against its closest already-selected passage: quantum states offer an alternative way to compute similarities and to represent the selected set as a whole. Rather than viewing quantum computing as a replacement for existing retrieval approaches, in this paper we treat it as a computational paradigm that addresses these two aspects directly, one per proposed reranker.

This paper addresses this opportunity by designing and validating a retrieve-then-rerank method that jointly optimises content quality and redundancy control. Concretely, we integrate quantum-inspired\footnote{\emph{Quantum-inspired} refers to methods that adopt concepts from quantum theory, but are executed on classical hardware.} and quantum-compatible\footnote{\emph{Quantum-compatible} refers to methods that can be implemented on quantum hardware or simulated quantum circuits.} optimisation mechanisms into the reranking stage of a query-focused, multi-document pipeline in order to promote informative, relevant, and non-redundant contexts. Our general objective is therefore to study whether these mechanisms can improve the relevance--redundancy trade-off, and at what computational cost, while preserving robustness across different domains and downstream settings. The main contributions of this work are:
\begin{itemize}[itemsep=2pt, topsep=1pt, parsep=1pt]
  \item We propose a novel retrieve-then-rerank pipeline that incorporates quantum computing principles into the passage selection stage, yielding two rerankers that each address a distinct aspect of Classical MMR's redundancy term: QMMR-pure, executable on NISQ hardware, and QMMR-inspired, executable on classical hardware.
  \item We introduce a multi-paradigm quality criterion that combines complementary views of usefulness, with special emphasis on content quality and redundancy mitigation.
  \item We provide an empirical analysis of the proposed approach across multiple domains to assess its generalisation behaviour.
  \item We compare its behaviour when the retrieved context is consumed extractively and abstractively, which helps clarify when redundancy-aware reranking is most beneficial within a RAG pipeline.
\end{itemize}

Taken together, these contributions position our work at the intersection of information retrieval and quantum-inspired computational methods.

\section{Related Work}\label{sec:related-work}

Our work lies at the intersection of three research areas: query-focused retrieval and summarisation, quantum computing, and their emerging combination.

\subsubsection{Query-Focused Retrieval and Redundancy Control.}
Automatic text summarisation has been approached through two complementary paradigms: \emph{extractive methods}, which select and concatenate relevant passages from source documents, and \emph{abstractive methods}, which generate new text synthesising source content~\cite{zhang2023systematic}.

In the multi-document and query-focused setting, the core challenge is not only identifying salient content relevant to a user query, but also controlling redundancy across related documents~\cite{mojrianNovelExtractiveMultidocument2021}. This mirrors the long-standing retrieval problem of novelty and diversity in ranking, where the utility of a retrieved item depends on what has already been ranked above it~\cite{clarke2008novelty,santos2015diversification}.

Redundancy detection strategies have traditionally been addressed by using different language level analysis~\cite{DBLP:journals/csi/LloretP13}, clustering techniques~\cite{fukumoto-etal-2010-eliminating,QAROUSH2025128631}, or similarity-based approaches~\cite{DBLP:journals/lre/SrivastavaPA22,Ge2025.08.23.671949} between passages of topic-related documents.
Moreover, while multi-objective optimisation techniques have been explored to balance coverage and redundancy~\cite{PLN6272}, this dual objective is typically addressed through greedy selection strategies, such as MMR~\cite{goldstein-carbonell-1998-summarization}. Originally formulated as a diversity-based reranking criterion for retrieval, MMR iteratively selects the passage that best balances its relevance to the query against its similarity to the passages already selected:
\begin{equation}
\underset{r_i \in \mathcal{R} \setminus \mathcal{S}}{\arg\max} \left[ \lambda \cdot \mathrm{rel}(r_i, q) - (1-\lambda) \cdot \max_{r_j \in \mathcal{S}} \cos(r_i, r_j) \right]
\label{eq:mmr}
\end{equation}

\noindent where $\lambda \in [0,1]$ controls the relevance--diversity trade-off and $\mathcal{S}$ is the set of already selected passages.

\subsubsection{Quantum Computing.}
Different from classical computing, quantum computing emerges as a novel paradigm that exploits superposition, entanglement, and interference to process information in ways classical computers cannot. Current devices operate in the Noisy Intermediate-Scale Quantum (NISQ) era, characterised by limited qubit counts and noise that prevents error correction~\cite{preskillQuantumComputingNISQ2018}. This constrains viable circuits to shallow depths, motivating hybrid quantum-classical algorithms and quantum-inspired methods executable on classical hardware~\cite{rangaQuantumMachineLearning2024,torresQuantumEnhancedMachineLearning2025}.

Three quantum primitives are central to our approach. \emph{Amplitude encoding}~\cite{rangaQuantumMachineLearning2024} represents a normalised classical vector $\hat{v} \in \mathbb{R}^{2^m}$ as a quantum state $|\psi\rangle = \sum_{k} \hat{v}_k |k\rangle$, achieving exponential compression: $2^m$ classical dimensions require only $m$ qubits. The \emph{SWAP test} estimates the quantum overlap $|\langle\psi_i|\psi_j\rangle|^2$ between two states via a $(2m{+}1)$-qubit circuit, providing a quantum analogue of cosine-squared similarity~\cite{cavarWordTextSimilarity2025}. Finally, \emph{density matrices} generalise pure states to mixed states: given a set $\mathcal{S}$ of states $\{|\psi_x\rangle\}$, the equal-weight mixture $\rho_\mathcal{S} = \frac{1}{|\mathcal{S}|}\sum_x |\psi_x\rangle\langle\psi_x|$ encodes their joint distribution in a single operator~\cite{nielsenQuantumComputationQuantum2000}.

\subsubsection{Quantum Computing for Retrieval and Summarisation.}
The connection between quantum mechanics and information retrieval was formalised by van Rijsbergen~\cite{vanRijsbergen2004}, who proposed Hilbert spaces as a natural framework for representing documents and queries. Building on this, Zuccon and Azzopardi~\cite{zucconUsingQuantumProbability2010} proposed the Quantum Probability Ranking Principle (QPRP), modelling inter-document dependencies through quantum interference to improve the diversity of document rankings. Closer to summarisation, the connection was analysed in~\cite{piwowarski2012using}, where density matrices derived from Latent Semantic Analysis (LSA) were used to identify topic clusters and select representative sentences in multi-document settings. Chettah and Draa~\cite{chettahQuantumInspiredGeneticAlgorithm2021a} introduced a quantum-inspired genetic algorithm for extractive summarisation, showing that quantum-inspired optimisation can reduce summary redundancy without quantum hardware.

However, these works share a common limitation: they either represent the full corpus as a static quantum state~\cite{piwowarski2012using}, model dependence at the level of the whole ranking rather than inside a budgeted selection criterion~\cite{zucconUsingQuantumProbability2010}, or apply quantum principles to optimisation without integrating them into the passage similarity computation~\cite{chettahQuantumInspiredGeneticAlgorithm2021a}.
To the best of our knowledge, no previous work directly adapts MMR to the quantum paradigm. As novelty, our work adopts the MMR classical redundancy technique and integrates quantum computing principles directly into it, thus bringing a novel manner to compute information duplication. We propose two variants: one executable on NISQ quantum hardware via SWAP test circuits, and one quantum-inspired formulation that exploits density matrices as an incremental redundancy measure on classical hardware. Both are evaluated across multiple domains and compared against Classical MMR and a No-MMR strategy.

\section{Retrieve-then-Rerank Method}\label{sec:method}

Our query-focused multi-document pipeline follows a retrieve-then-rerank approach, building upon the IISR-2 architecture proposed by Chih et al.~\cite{chihNCUIISRBiomedicalQuestion}. Given a query $q$ and a document collection $\mathcal{D}$, the method proceeds in four stages:

\begin{enumerate}[itemsep=2pt, topsep=1pt, parsep=1pt]
  \item \textbf{Document retrieval.} BM25~\cite{bm25} selects the $I$ documents from $\mathcal{D}$ that are most relevant to the query $q$.
  \item \textbf{Passage retrieval.} All sentences are extracted from the retrieved documents and used as retrieval units, i.e., passages. BM25 is then again applied at passage level to select the $N$ most relevant to the query $q$, forming the candidate set $\mathcal{R} = \{r_1, \ldots, r_N\}$.
  \item \textbf{Reranking strategies.} A reranker iteratively selects $K$ passages from $\mathcal{R}$, balancing relevance to $q$ against semantic redundancy among the selected passages. We consider four alternatives: three MMR-based strategies, namely one classical MMR approach and two quantum variants, and a simple reranking strategy that does not use MMR or explicitly consider redundancy. All of them are explained in more detail in Section~\ref{sec:rerankingStrategies}.
  \item \textbf{Summary construction.} The $K$ selected passages are used in one of two ways. In the extractive setting, they are concatenated in selection order and returned directly as the summary, truncated to $W$ words. In the abstractive setting, they are concatenated as context and provided to an LLM, in particular \texttt{meta-llama/Llama-3.1-8B-Instruct}, with a structured prompt to produce the final summary, constrained to $W$ words. The prompt instructs the model to summarise the provided context clearly and concisely within the word budget, to rely exclusively on that context, and to output only the answer. The full prompt is given in Appendix~\ref{ap:prompts}.
\end{enumerate}

\subsection{Reranking Strategies}
\label{sec:rerankingStrategies}
The four evaluated reranking strategies are described below: a classical strategy with no redundancy control, a classical MMR strategy, and two quantum strategies that replace cosine-based similarity with quantum-mechanical measures of similarity and redundancy.

\begin{itemize}[itemsep=2pt, topsep=1pt, parsep=1pt]
\item \textbf{No-MMR.}
The No-MMR strategy uses the BGE reranker~\cite{bge_embedding} to score relevance between the query and each candidate passage, selecting the $K$ passages with the highest relevance scores directly. No redundancy penalty is applied during selection, making it the simplest strategy in the pipeline and the natural baseline against which the effect of redundancy control introduced by the remaining strategies is measured.

\item \textbf{Classical MMR.}
Building on the same relevance scores produced by the BGE reranker, this strategy adds a redundancy penalty at each selection step following Equation~\ref{eq:mmr}. Redundancy is measured as cosine similarity between dense embeddings.

\item \textbf{QMMR-pure.}
The QMMR-pure reranking approach is a direct translation of MMR to the quantum paradigm. Each passage $r_i$ and query $q$ are represented as quantum states via amplitude encoding. Since this technique requires the vector dimension to be a power of 2, and since shallower circuits are less susceptible to decoherence in the NISQ era, embeddings ($d=768$) are first projected to $n = 2^m$ components via PCA, selecting $m$ to balance information retention against circuit depth:
\begin{equation}
|\psi_i\rangle = \sum_{k=0}^{n-1} \hat{e}_k^{(i)} |k\rangle, \qquad \|\hat{\mathbf{e}}^{(i)}\|_2 = 1
\end{equation}

Quantum similarity is estimated via the SWAP test~\cite{cavarWordTextSimilarity2025}, a $(2m+1)$-qubit circuit that yields $|\langle\psi_i|\psi_j\rangle|^2$ from $n_\text{shots}$ circuit executions. In our experiments, the outcome distribution of the SWAP test, $P(0) = \frac{1 + |\langle\psi_i|\psi_j\rangle|^2}{2}$, is sampled exactly as a binomial with $n_\text{shots} = 1200$ instead of simulating the circuit. On 30 state pairs, the sampled outcomes are statistically indistinguishable from those of the Qiskit Aer simulator (Kolmogorov–Smirnov test, $p = 0.32$). Results for QMMR-pure are averaged over five (extractive) and three (abstractive) random seeds. All other strategies are deterministic, so they are reported from a single run. The MMR selection criterion becomes:
\begin{equation}
\underset{r_i \in \mathcal{R} \setminus \mathcal{S}}{\arg\max} \left[ \lambda \cdot |\langle\psi_q|\psi_i\rangle|^2 - (1-\lambda) \cdot \max_{r_j \in \mathcal{S}} |\langle\psi_i|\psi_j\rangle|^2 \right]
\end{equation}

Although the SWAP test acts on $\mathcal{O}(\log d)$ qubits, preparing an amplitude-encoded state requires at least $\mathcal{O}(d)$ operations, so it offers no asymptotic advantage over computing the cosine directly.

\item \textbf{QMMR-inspired.}
QMMR-inspired is a novel quantum-inspired formulation that replaces the per-passage redundancy comparison with a density matrix representation of the selected set $\mathcal{S}$, i.e., the passages already chosen for the context. Each passage is a normalised embedding vector, which constitutes a valid quantum pure state: $|\psi_i\rangle \equiv \hat{v}_i$, since $\sum_k (\hat{v}_i^{(k)})^2 = 1$. Relevance is computed exactly as quantum fidelity without statistical noise: 
\begin{equation}
\mathrm{sim}_Q(r_i, q) = |\langle\psi_q|\psi_i\rangle|^2 = (\hat{v}_i \cdot \hat{v}_q)^2 = \cos^2(\theta_{iq})
\end{equation}

The selected set $\mathcal{S}$ is represented as an equal-weight density matrix $\rho_\mathcal{S}$, updated incrementally at each iteration without recomputing from scratch:\vspace{-0.4em}
\begin{align}
\rho_{\mathcal{S}}^{(k)} &= \frac{1}{k}\sum_{x=1}^{k}|\psi_x\rangle\langle\psi_x| \\ \nonumber
&= \frac{k-1}{k}\,\rho_{\mathcal{S}}^{(k-1)} + \frac{1}{k}\,|\psi_\mathrm{new}\rangle\langle\psi_\mathrm{new}|
\end{align}

The redundancy of candidate $r_i$ with respect to $\mathcal{S}$ is the expectation value of $\rho_\mathcal{S}$ on state $|\psi_i\rangle$:\vspace{-0.6em}
\begin{align}
\mathrm{red}_Q(r_i, \mathcal{S}) &= \langle\psi_i|\rho_{\mathcal{S}}|\psi_i\rangle \\ \nonumber
&= \frac{1}{k}\sum_{r_x \in \mathcal{S}}|\langle\psi_x|\psi_i\rangle|^2 = \hat{v}_i^\top \rho_{\mathcal{S}}\, \hat{v}_i \nonumber
\end{align}

This is the average fidelity with the selected passages, as opposed to the maximum used in Classical MMR and QMMR-pure. It arises intrinsically from representing the selected set as a mixed state: $\langle\psi_i|\rho_\mathcal{S}|\psi_i\rangle$ is the natural quantum-mechanical measure of overlap between a pure state and a mixture, with no per-passage iteration required. The selection criterion is:\vspace{-0.2em}
\begin{equation}
\underset{r_i \in \mathcal{R} \setminus \mathcal{S}}{\arg\max} \left[ \lambda \cdot |\langle\psi_q|\psi_i\rangle|^2 - (1-\lambda) \cdot \langle\psi_i|\rho_{\mathcal{S}}|\psi_i\rangle \right]
\end{equation}

Because $\rho_\mathcal{S}$ is maintained incrementally, all $N$ redundancies are updated with a single matrix-vector product after each selection, i.e., $\mathcal{O}(N \cdot K)$ similarity evaluations in total. The original MMR formulation recomputes that maximum at every step, at $\mathcal{O}(N \cdot K^2)$ (see Appendix~\ref{ap:complexity}). On classical hardware the quadratic form costs $\mathcal{O}(d^2)$ per candidate. On fault-tolerant quantum hardware, $\langle\psi_i|\rho_{\mathcal{S}}|\psi_i\rangle$ is itself a SWAP test between $\rho_\mathcal{S}$ and $|\psi_i\rangle$, so $\rho_\mathcal{S}$ could be prepared via qRAM and the redundancy term evaluated directly at $\mathcal{O}(\log d)$.

An emergent property of this formulation is quantum purity $\mathcal{P}(\rho_\mathcal{S}) = \mathrm{Tr}(\rho_\mathcal{S}^2) \in [1/K,\, 1]$: the value approaches $1/K$ when selected passages are semantically orthogonal (minimal redundancy) and $1$ when they are identical (maximal redundancy). This provides a redundancy measure grounded directly in the quantum formalism.
\end{itemize}

\section{Experimental Setup}\label{sec:experiments}

To provide a comprehensive assessment, we define two evaluation scenarios. First, the \emph{External Evaluation} contextualises our approach within the broader literature by benchmarking our systems against representative, dataset-specific State-of-the-Art (SOTA) systems. Second, the \emph{Internal Evaluation} isolates the effect of the redundancy control mechanisms by comparing all four reranking strategies under identical conditions.

\subsection{Datasets}\label{sec:datasets}

We evaluate the four strategies on six test datasets spanning biomedical, news, scientific, and opinion domains. For each dataset, we test both extractive summarisation, by directly concatenating the $K$ selected passages, and abstractive summarisation, by using them as LLM context. When queries are not provided, we use the title or a derived query as input.

\begin{itemize}[itemsep=2pt, topsep=1pt, parsep=1pt]
  \item \textbf{BioASQ 13b}~\cite{tsatsaronisOverviewBIOASQLargescale2015,kritharaRoadManualAutomatic2023,kritharaBioASQQAManuallyCurated2023} is a biomedical question answering dataset where each question is paired with relevant PubMed abstracts and a reference summary. 
  \item \textbf{DUC 2006}~\cite{Dang2006OverviewOD} is a news summarisation benchmark with 50 topics, each paired with $\sim$25 news articles and 4 human reference summaries, with explicit queries.
  \item \textbf{DUC 2007}~\cite{dang2007overview} is its successor, with 45 topics of the same structure and explicit queries.
  \item \textbf{Multi-XScience}~\cite{lu2020multixsciencelargescaledatasetextreme} pairs a paper abstract with several related-work abstracts, adapted to the query-focused setting using the abstract as query. 
  \item \textbf{SPACE}~\cite{angelidis2020extractiveopinionsummarizationquantized} is an opinion summarisation dataset built from hotel reviews, adapted by deriving a query from the summarised aspect.
  \item \textbf{QMDSCNN}~\cite{pasunuru2021dataaugmentationabstractivequeryfocused} is a query-focused dataset derived from CNN/DailyMail articles, providing query-document-summary triples in the news domain. 
\end{itemize}

 Their corpus statistics, together with the dataset-specific pipeline parameters ($I$, $N$, $K$, and $W$) derived from them, are reported in Table~\ref{tab:dataset_stats}. For the QMMR strategies, the PCA dimensionality was set to $n=32$ components, the point at which explained variance stabilises without a meaningful increase in circuit noise sensitivity. The projection is fitted separately for each query on the embeddings of the query and its $N$ candidate passages, using an exact singular value decomposition so that results are deterministic.

\begin{table}[h!]
\centering
\caption{Corpus statistics for the test splits (top) and dataset-specific system configurations (bottom). Passage length is in words. $I$: top documents retrieved via BM25 from $\mathcal{D}$; $N$: candidate passages extracted; $K$: passages selected during reranking; $W$: maximum word limit enforced during generation.}
\vspace{1em}
\label{tab:dataset_stats}
\resizebox{\textwidth}{!}{%
\begin{tabular}{l | cccccc}
 & \textbf{BioASQ} & \textbf{SPACE} & \textbf{DUC 2007}  & \textbf{DUC 2006} & \textbf{Multi-XScience} & \textbf{QMDSCNN} \\
\midrule
Average documents per query & 25.7 & 100.0 & 22.0 & 25.0 & 3.4 & 6.5 \\
Average passages per query & 271.6 & 910.6 & 496.4 & 692.4 & 25.2 & 104.2 \\
Average passage length & 20.9 & 15.7 & 21.7 & 21.9 & 20.8 & 18.2 \\
Average sentences per reference summary & 2.8 & 2.6 & 14.7 & 15.7 & 5.2 & 4.1  \\
Average words per reference summary & 50.3 & 32.4 & 243.9 & 246.8 & 101.3 & 46.5 \\
Number of queries & 340 & 175 & 45 & 50 & 5093 & 11490 \\
\midrule
Retrieved documents $I$ & 128 & 100 & 25 & 25 & 18 & 8 \\
Candidate passages $N$ & 85 & 150 & 150 & 150 & 32 & 35 \\
Selected passages $K$ & 3 & 3 & 12 & 12 & 5 & 3 \\
Maximum words $W$ & 55 & 35 & 245 & 250 & 105 & 50 \\
\bottomrule
\end{tabular}
}
\end{table}

\subsection{Evaluation Metrics}\label{sec:metrics}

We assess \emph{summary quality} ($Q$) via F1 values on ROUGE-1, ROUGE-2, ROUGE-SU4, ROUGE-L~\cite{lin-2004-rouge} and BERTScore~\cite{zhangBERTScoreEvaluatingText2020} ($Q^{R1}$, $Q^{R2}$, $Q^{RSU4}$, $Q^{RL}$, and $Q^{BS}$, respectively). To measure \emph{redundancy} ($R$), we compute mean pairwise bigram Jaccard similarity (lexical, denoted by superscript $lex$) and mean pairwise cosine similarity between dense embeddings (semantic, denoted by superscript $sem$) among the output passages. Bigram Jaccard is preferred over ROUGE-2 because it is a symmetric set-based coefficient that captures local word-order overlap, while cosine similarity over dense embeddings complements it by capturing paraphrastic overlap that lexical metrics miss. Both redundancy measures are computed at the context level (over the $K$ selected passages before generating the summary, denoted by subscript $\mathcal{C}$) and the summary level (over the generated summary sentences, denoted by subscript $\mathcal{S}$).
For example, $R^{sem}_{\mathcal{S}}$ denotes the semantic redundancy measured over the generated summary.

To jointly evaluate quality while penalising repetition, we define the \emph{Quality-Redundancy Balance} ($\mathcal{H}$) as the harmonic mean of a quality metric (concretely, $Q^{BS}$) and the complement of redundancy ($1 - R$).
For instance, using semantic redundancy at the summary level, this is computed as: \vspace{-0.6em}
\begin{equation}
\mathcal{H}^{sem}_{\mathcal{S}} = \frac{2 \cdot Q^{BS} \cdot (1 - R_{\mathcal{S}}^{sem})}{Q^{BS} + (1 - R_{\mathcal{S}}^{sem})}
\end{equation}

\noindent Analogous variants are defined for lexical redundancy (e.g., $\mathcal{H}^{lex}_{\mathcal{S}}$) and at the context level (e.g., $\mathcal{H}^{sem}_{\mathcal{C}}$). We additionally report average reranking time per query ($T$) to characterise computational cost.

\subsection{Implementation}\label{sec:computational_setup}

Quantum circuits are simulated via Qiskit~\cite{qiskit2024}. We encode passages using \texttt{all\-\hspace{0pt}-mpnet\-\hspace{0pt}-base\-\hspace{0pt}-v2}~\cite{reimersSentenceBERTSentenceEmbeddings2019}, while cross-encoder relevance is scored via \texttt{bge\-\hspace{0pt}-reranker\-\hspace{0pt}-v2\-\hspace{0pt}-m3}~\cite{liu2025llama2vecunsupervisedadaptationlarge,chen2025m3embeddingmultilingualitymultifunctionalitymultigranularity} and summary generation is powered by \texttt{Llama-3.1-8B-Instruct} via HuggingFace~\cite{wolf2020huggingfacestransformersstateoftheartnatural}. All experiments were executed on a SLURM-managed node, with each job allocated an NVIDIA RTX 4090 GPU (24GB VRAM), 8 CPU cores, and 10GB of RAM.

\section{Results and Discussion}\label{sec:results}

This section presents and discusses the results, structured according to the evaluation scenarios defined in Section~\ref{sec:experiments}. The parameter $\lambda$ was set to $0.6$ across all datasets: it was selected on a held-out validation set using Classical~MMR in extractive mode (isolating the reranking effect from LLM variability) by maximising $\mathcal{H}_{\mathcal{C}}^{sem}$, which reflects the reranker's quality-redundancy balance prior to generation (see Appendix~\ref{ap:lambda}).

\subsection{External Evaluation}
\label{sec:external_eval}

Table~\ref{tab:sota_comparison} contextualises our results against the established SOTA landscape for each dataset, reported as an interval $[\text{min}, \text{max}]$ over the scores achieved by representative systems in the literature. Notably, SPACE is excluded from this comparison, as, to the best of our knowledge, no summarisation model has been explicitly benchmarked on it for the specific task addressed in this work.

\begin{table}[h!]
\centering
\caption{External evaluation against domain-specific SOTA models, as percentages (\%). SOTA bounds are synthesised from~\cite{bioasq13b_leaderboard} (BioASQ), \cite{xu-lapata-2021-generating,pasunuru2021dataaugmentationabstractivequeryfocused} (DUC), \cite{peper-etal-2024-pelms,caciularu2023peekacrossimprovingmultidocument} (Multi-XScience) and \cite{pasunuru2021dataaugmentationabstractivequeryfocused,caciularu2023peekacrossimprovingmultidocument} (QMDSCNN). $^\dagger$For BioASQ (Task 13b, Phase B) the SOTA bounds aggregate the top-5 systems per test batch in the Ideal Answers task, and use gold-standard documents and snippets as input, heavily advantaging them over our end-to-end retrieval pipeline. QMMR-pure: mean $\pm$ std over 3 seeds. }
\vspace{1em}
\label{tab:sota_comparison}
\resizebox{\textwidth}{!}{%
\begin{tabular}{ll|c|cccc}
\toprule
\textbf{Dataset} & \textbf{Metric} & \textbf{SOTA} & \textbf{No-MMR} & \textbf{Classical MMR} & \textbf{QMMR-inspired} & \textbf{QMMR-pure} \\
\midrule
\multirow{2}{*}{BioASQ$^\dagger$}
 & $Q^{R2}$   & [26.18, 28.61] & 31.15 & 30.46 & 26.86 & 26.74{\tiny$\pm$0.55} \\
 & $Q^{RSU4}$ & [25.12, 27.42] & 29.95 & 29.22 & 25.79 & 25.82{\tiny$\pm$0.51}  \\
\midrule
\multirow{3}{*}{DUC 2007}
 & $Q^{R1}$   & [10.01, 47.90] & 39.57 & 35.38 & 35.15 & 34.52{\tiny$\pm$0.97} \\
 & $Q^{R2}$   & [4.15, 14.10] & 14.58 & 12.62 & 11.55 & 10.95{\tiny$\pm$0.32} \\
 & $Q^{RSU4}$ & [3.18, 19.10] & 17.44 & 14.87 & 14.67 & 13.93{\tiny$\pm$0.41} \\
\midrule
\multirow{3}{*}{DUC 2006}
 & $Q^{R1}$   & [22.96, 45.70] & 39.97 & 38.69 & 37.00 & 36.67{\tiny$\pm$0.48} \\
 & $Q^{R2}$   & [3.83, 11.20] & 12.84 & 11.97 & 11.38 & 10.35{\tiny$\pm$0.40} \\
 & $Q^{RSU4}$ & [7.89, 17.00] & 16.20 & 15.30 & 14.65 & 13.91{\tiny$\pm$0.44} \\
\midrule
\multirow{4}{*}{Multi-XScience}
 & $Q^{R1}$ & [25.40, 33.90] & 23.35 & 23.26 & 23.08 & 23.12{\tiny$\pm$0.07} \\
 & $Q^{R2}$ & [3.50, 8.10] & 3.76 & 3.70 & 3.68 & 3.68{\tiny$\pm$0.01} \\
 & $Q^{RL}$ & [14.30, 19.40] & 13.49 & 13.41 & 13.37 & 13.39{\tiny$\pm$0.02} \\
 & $Q^{BS}$ & [51.90, 56.00] & 55.48 & 55.41 & 54.65 & 54.94{\tiny$\pm$0.09} \\
\midrule
\multirow{3}{*}{QMDSCNN}
 & $Q^{R1}$ & [36.10, 38.88] & 33.31 & 32.65 & 31.81 & 31.11{\tiny$\pm$0.05} \\
 & $Q^{R2}$ & [14.30, 18.30] & 13.62 & 13.25 & 12.63 & 12.22{\tiny$\pm$0.03} \\
 & $Q^{RL}$ & [30.90, 37.20] & 25.11 & 24.73 & 23.93 & 23.57{\tiny$\pm$0.06} \\
\bottomrule
\end{tabular}%
}
\end{table}

As observed, despite operating in a generalised zero-shot setting, our approach remains highly competitive against highly optimised, domain-specific SOTA systems, falling comfortably within, or even above, the established performance bounds for the DUC benchmarks, though below them for QMDSCNN. In the highly specialised biomedical domain (BioASQ), our classical strategies (No-MMR and Classical MMR) score above the strict top-5 SOTA interval, while our quantum strategies fall within it; given the different evaluation setup noted in Table~\ref{tab:sota_comparison}, this comparison is only indicative. Furthermore, in the scientific domain (Multi-XScience), our strategy approaches the upper bound of the SOTA interval for BERTScore (55.48 vs. 56.00). The minor gaps that remain in specific lexical metrics (e.g., ROUGE in QMDSCNN and R-1 and R-L in Multi-XScience) are expected given the architectural advantages of systems explicitly tailored or fine-tuned for their domains: whereas most top-performing SOTA architectures are heavily optimised for their respective tasks, our framework employs a general-purpose, instruction-tuned LLM (\texttt{Llama-3.1-8B-Instruct}) in a straightforward zero-shot capacity, augmented by modular MMR rerankers. Our quantum and classical MMR strategies therefore provide a domain-agnostic mechanism to mathematically control semantic redundancy, achieving competitive summaries without requiring costly dataset-specific retraining, labelled data, or heavily engineered task-specific heuristics.

\subsection{Internal Evaluation}
\label{sec:internal_eval}

\paragraph{Content quality is largely preserved across reranking strategies.}
Table~\ref{tab:redundancy_main} reports BERTScore ($Q^{BS}$), semantic redundancy ($R_{\mathcal{S}}^{sem}$), and the combined quality-redundancy balance ($\mathcal{H}_{\mathcal{S}}^{sem}$) for both settings. The introduction of redundancy control does not substantially degrade the raw content quality of the summaries. As expected, the No-MMR strategy achieves the highest raw quality scores ($Q^{BS}$). This behaviour is consistent with the well-documented phenomenon that standard overlap metrics, such as ROUGE, tend to increase with redundancy; by omitting redundancy constraints, the No-MMR strategy is free to include repetitive phrases that artificially maximise token matches. While the quantum strategies exhibit a more conservative scoring profile in highly specialised domains (e.g., BioASQ), this slight decrease must be contextualised within their operational constraints. Both QMMR-pure and QMMR-inspired achieve these results while operating under severe dimensionality reduction---projecting the original dense embeddings down to only 32 PCA components---to remain viable for NISQ hardware, which demonstrates that the quantum formulations preserve the essential semantic structure of the document space without sacrificing core relevance.

\begin{table}[h!]
    \centering
      \caption{BERTScore ($Q^{BS}$), semantic redundancy ($R_{\mathcal{S}}^{sem}$, lower is better) and quality-redundancy balance ($\mathcal{H}_{\mathcal{S}}^{sem}$, higher is better). Parentheses: relative \% change with respect to the No-MMR strategy. Bold: best strategy per dataset, metric and setting. QMMR-pure: mean over five (extractive) and three (abstractive) seeds.}
      \vspace{1em}
    \label{tab:redundancy_main}
    \setlength{\tabcolsep}{3pt}
  \resizebox{\textwidth}{!}{%
    \begin{tabular}{cll|cccccc}
        \toprule
        & \textbf{Metric} & \textbf{Strategy} & \textbf{BioASQ} & \textbf{SPACE} & \textbf{\makecell{DUC\\2007}} & \textbf{\makecell{DUC\\2006}} & \textbf{\makecell{Multi-\\XScience}} & \textbf{\makecell{QMDS\\CNN}} \\
        \midrule
        \multirow{12}{*}{\rotatebox[origin=c]{90}{\textbf{Extractive}}}
                 & \multirow{4}{*}{$Q^{BS}$} & No-MMR & \textbf{80.27} & \textbf{68.55} & \textbf{73.72} & \textbf{74.24} & \textbf{58.34} & \textbf{66.21} \\
                 & & Classical MMR & 77.24 ($\downarrow$3.8\%) & 66.33 ($\downarrow$3.3\%) & 70.75 ($\downarrow$4.0\%) & 72.68 ($\downarrow$2.1\%) & 57.83 ($\downarrow$0.9\%) & 64.98 ($\downarrow$1.9\%) \\
                 & & QMMR-inspired & 74.04 ($\downarrow$7.8\%) & 63.62 ($\downarrow$7.2\%) & 70.82 ($\downarrow$3.9\%) & 70.51 ($\downarrow$5.0\%) & 57.24 ($\downarrow$1.9\%) & 64.37 ($\downarrow$2.8\%) \\
                 & & QMMR-pure & 72.68 ($\downarrow$9.5\%) & 63.14 ($\downarrow$7.9\%) & 70.36 ($\downarrow$4.6\%) & 69.96 ($\downarrow$5.8\%) & 57.36 ($\downarrow$1.7\%) & 63.49 ($\downarrow$4.1\%) \\
        \cmidrule(lr){2-9}
                 & \multirow{4}{*}{$R_{\mathcal{S}}^{sem}$} & No-MMR & 64.35 & 56.93 & 47.75 & 47.86 & 41.26 & 48.93 \\
                 & & Classical MMR & 48.93 ($\downarrow$24.0\%) & \textbf{36.47 ($\downarrow$35.9\%)} & 32.99 ($\downarrow$30.9\%) & 38.02 ($\downarrow$20.6\%) & \textbf{33.24 ($\downarrow$19.4\%)} & 38.32 ($\downarrow$21.7\%) \\
                 & & QMMR-inspired & 51.54 ($\downarrow$19.9\%) & 42.18 ($\downarrow$25.9\%) & 36.87 ($\downarrow$22.8\%) & 32.44 ($\downarrow$32.2\%) & 38.34 ($\downarrow$7.1\%) & 37.91 ($\downarrow$22.5\%) \\
                 & & QMMR-pure & \textbf{46.68 ($\downarrow$27.5\%)} & 40.00 ($\downarrow$29.7\%) & \textbf{31.20 ($\downarrow$34.7\%)} & \textbf{30.69 ($\downarrow$35.9\%)} & 37.52 ($\downarrow$9.1\%) & \textbf{35.43 ($\downarrow$27.6\%)} \\
        \cmidrule(lr){2-9}
                 & \multirow{4}{*}{$\mathcal{H}_{\mathcal{S}}^{sem}$} & No-MMR & 49.37 & 52.90 & 61.15 & 61.26 & 58.54 & 57.66 \\
                 & & Classical MMR & 61.49 ($\uparrow$24.5\%) & \textbf{64.90 ($\uparrow$22.7\%)} & 68.83 ($\uparrow$12.5\%) & 66.91 ($\uparrow$9.2\%) & \textbf{61.98 ($\uparrow$5.9\%)} & 63.28 ($\uparrow$9.8\%) \\
                 & & QMMR-inspired & 58.58 ($\uparrow$18.7\%) & 60.58 ($\uparrow$14.5\%) & 66.75 ($\uparrow$9.2\%) & 69.00 ($\uparrow$12.6\%) & 59.37 ($\uparrow$1.4\%) & 63.21 ($\uparrow$9.6\%) \\
                 & & QMMR-pure & \textbf{61.51 ($\uparrow$24.6\%)} & 61.53 ($\uparrow$16.3\%) & \textbf{69.57 ($\uparrow$13.8\%)} & \textbf{69.63 ($\uparrow$13.7\%)} & 59.81 ($\uparrow$2.2\%) & \textbf{64.02 ($\uparrow$11.0\%)} \\
        \midrule
        \multirow{12}{*}{\rotatebox[origin=c]{90}{\textbf{Abstractive}}}
                 & \multirow{4}{*}{$Q^{BS}$} & No-MMR & \textbf{77.82} & \textbf{67.92} & \textbf{74.24} & \textbf{75.42} & \textbf{55.48} & \textbf{64.69} \\
                 & & Classical MMR & 76.37 ($\downarrow$1.9\%) & 65.88 ($\downarrow$3.0\%) & 72.45 ($\downarrow$2.4\%) & 73.64 ($\downarrow$2.4\%) & 55.41 ($\downarrow$0.1\%) & 63.81 ($\downarrow$1.4\%) \\
                 & & QMMR-inspired & 75.07 ($\downarrow$3.5\%) & 63.97 ($\downarrow$5.8\%) & 71.51 ($\downarrow$3.7\%) & 71.76 ($\downarrow$4.9\%) & 54.65 ($\downarrow$1.5\%) & 62.85 ($\downarrow$2.8\%) \\
                 & & QMMR-pure & 74.65 ($\downarrow$4.1\%) & 63.60 ($\downarrow$6.4\%) & 71.35 ($\downarrow$3.9\%) & 71.48 ($\downarrow$5.2\%) & 54.94 ($\downarrow$1.0\%) & 62.07 ($\downarrow$4.1\%) \\
        \cmidrule(lr){2-9}
                 & \multirow{4}{*}{$R_{\mathcal{S}}^{sem}$} & No-MMR & 10.20 & 27.09 & 45.23 & 50.96 & 44.58 & 6.14 \\
                 & & Classical MMR & \textbf{6.29 ($\downarrow$38.3\%)} & 17.23 ($\downarrow$36.4\%) & \textbf{41.63 ($\downarrow$8.0\%)} & 48.51 ($\downarrow$4.8\%) & \textbf{42.36 ($\downarrow$5.0\%)} & \textbf{5.44 ($\downarrow$11.4\%)} \\
                 & & QMMR-inspired & 7.95 ($\downarrow$22.0\%) & 17.60 ($\downarrow$35.0\%) & 46.17 ($\uparrow$2.1\%) & 46.20 ($\downarrow$9.3\%) & 43.47 ($\downarrow$2.5\%) & 5.96 ($\downarrow$2.9\%) \\
                 & & QMMR-pure & 7.03 ($\downarrow$31.1\%) & \textbf{14.49 ($\downarrow$46.5\%)} & 41.73 ($\downarrow$7.7\%) & \textbf{44.67 ($\downarrow$12.3\%)} & 43.41 ($\downarrow$2.6\%) & 5.74 ($\downarrow$6.5\%) \\
        \cmidrule(lr){2-9}
                 & \multirow{4}{*}{$\mathcal{H}_{\mathcal{S}}^{sem}$} & No-MMR & 83.38 & 70.33 & 63.04 & 59.43 & 55.45 & \textbf{76.59} \\
                 & & Classical MMR & \textbf{84.16 ($\uparrow$0.9\%)} & \textbf{73.37 ($\uparrow$4.3\%)} & \textbf{64.66 ($\uparrow$2.6\%)} & 60.60 ($\uparrow$2.0\%) & \textbf{56.50 ($\uparrow$1.9\%)} & 76.20 ($\downarrow$0.5\%) \\
                 & & QMMR-inspired & 82.70 ($\downarrow$0.8\%) & 72.03 ($\uparrow$2.4\%) & 61.42 ($\downarrow$2.6\%) & 61.49 ($\uparrow$3.5\%) & 55.57 ($\uparrow$0.2\%) & 75.35 ($\downarrow$1.6\%) \\
                 & & QMMR-pure & 82.81 ($\downarrow$0.7\%) & 72.95 ($\uparrow$3.7\%) & 64.15 ($\uparrow$1.8\%) & \textbf{62.38 ($\uparrow$5.0\%)} & 55.75 ($\uparrow$0.5\%) & 74.85 ($\downarrow$2.3\%) \\
        \bottomrule
    \end{tabular}
  }
\end{table}

\paragraph{Redundancy reduces considerably with quantum strategies.}
As shown in the extractive block of Table~\ref{tab:redundancy_main}, all MMR variants successfully and considerably decrease semantic redundancy compared to the No-MMR strategy. The effectiveness of this control is highly domain-dependent, and the quantum strategies prove particularly effective: QMMR-pure achieves the strongest redundancy reductions in the general news domain (DUC~2006, DUC~2007, and QMDSCNN), reducing semantic redundancy by up to 35.9\% and yielding the highest overall quality-redundancy balance ($\mathcal{H}_{\mathcal{S}}^{sem}$). In the biomedical domain (BioASQ), QMMR-pure minimises absolute redundancy the most (27.5\%) and yields a marginally higher $\mathcal{H}_{\mathcal{S}}^{sem}$ than Classical MMR (61.51 vs. 61.49); Classical MMR dominates in the scientific (Multi-XScience) and opinion (SPACE) domains, reducing redundancy by 35.9\% in the latter. This suggests that replacing cosine similarity with quantum-mechanical measures of overlap provides a highly rigorous mechanism for maximising information coverage in long-document settings, a benefit that QMMR-inspired achieves to a lesser extent.

\paragraph{LLMs act as a natural redundancy normaliser.}
Comparing the extractive and the abstractive blocks of Table~\ref{tab:redundancy_main}, a pattern emerges: for short summaries, semantic redundancy decreases substantially regardless of the reranking strategy applied (e.g., from 64.35 to 10.20 in BioASQ and from 56.93 to 27.09 in SPACE), but not for longer ones (DUC, Multi-XScience). This compression effect implies that the LLM inherently absorbs and resolves much of the input redundancy, acting as a natural normaliser that yields low-redundancy summaries by default. Because the LLM smooths out these input differences, the performance gap between reranking strategies narrows. This underscores a critical insight for retrieval-augmented pipelines: the benefits of sophisticated, redundancy-aware rerankers are most fully realised when the retrieved context is consumed extractively, or in scenarios where LLM generation is tightly constrained to prevent hallucinations.

\paragraph{Reranking cost.}
Table~\ref{tab:rerank_time} reports the average reranking time per query. Because candidate selection operates strictly prior to generation, execution times are essentially identical across both summarisation styles. The classical approaches (No-MMR and Classical~MMR) are highly efficient, processing queries in under a second for all datasets, whereas the quantum strategies exhibit higher latency: QMMR-inspired introduces a moderate overhead, yet stays within the single-digit second range across all domains, while QMMR-pure incurs a substantial cost, particularly in the long-document DUC benchmarks, where it escalates to over 200 seconds per query. Most of the overhead of QMMR-inspired in Table~\ref{tab:rerank_time} comes from computing its embeddings on CPU in our implementation. The selection step itself, including the per-query PCA projection, takes under 5\,ms per query.

\begin{table}[h!]
    \centering
    \caption{Average reranking time per query, in seconds, for the extractive and the abstractive settings.}
    \vspace{1em}
    \label{tab:rerank_time}
    \resizebox{\textwidth}{!}{%
    \begin{tabular}{l|cccc|cccc}
        \toprule
        & \multicolumn{4}{c|}{\textbf{Extractive}} & \multicolumn{4}{c}{\textbf{Abstractive}} \\
        \cmidrule(lr){2-5}\cmidrule(lr){6-9}
        \textbf{Dataset} & \makecell{No\\MMR} & \makecell{Classical\\MMR} & \makecell{QMMR-\\inspired} & \makecell{QMMR-\\pure}
                         & \makecell{No\\MMR} & \makecell{Classical\\MMR} & \makecell{QMMR-\\inspired} & \makecell{QMMR-\\pure} \\
        \midrule
        BioASQ         & 0.19 & 0.18 & 2.31 & 10.21  & 0.18 & 0.18 & 2.32 & 10.20 \\
        SPACE          & 0.26 & 0.24 & 3.15 & 17.03  & 0.24 & 0.24 & 3.20 & 17.04 \\
        DUC 2007       & 0.56 & 0.55 & 4.85 & 223.20 & 0.55 & 0.55 & 4.99 & 223.14 \\
        DUC 2006       & 0.57 & 0.60 & 5.01 & 229.69 & 0.56 & 0.57 & 5.06 & 229.89 \\
        Multi-XScience & 0.09 & 0.09 & 2.05 & 5.71   & 0.09 & 0.09 & 2.04 & 5.71 \\
        QMDSCNN        & 0.07 & 0.07 & 0.93 & 4.04   & 0.07 & 0.07 & 0.93 & 4.04 \\
        \bottomrule
    \end{tabular}
    }
\end{table}

\paragraph{Comparison of the four reranking approaches.}\label{sec:discussion}
Each approach serves distinct operational needs. The No-MMR strategy maximises raw relevance but is highly redundant, and Classical~MMR provides a robust, low-latency baseline excelling in specialised domains. QMMR-pure minimises redundancy most effectively for general domains, but suffers from high latency due mainly to the SWAP test simulation overhead. Crucially, physical NISQ hardware would not alleviate this bottleneck for real-time inference, due to the massive overhead of circuit construction and repeated measurements ($n_\text{shots}$). Consequently, QMMR-inspired is the only quantum strategy that runs natively on classical hardware, with the same number of similarity evaluations as Classical MMR. In our experiments, however, it offers no clear gain over Classical MMR in the quality--redundancy balance.

\section{Conclusion and Future Work}\label{sec:conclusion}
We presented a query-focused, multi-document retrieve-then-rerank method for multi-document summarisation that integrates quantum computing principles into passage reranking to jointly optimise content quality and redundancy control. Across six datasets spanning biomedical, news, scientific, and opinion domains, it yields contexts and summaries that are both informative and non-redundant, remaining competitive with domain-specific SOTA systems in a fully zero-shot setting.

The main findings are as follows. First, quantum-based reranking reduces redundancy while preserving summary quality, with reductions of up to 46.5\% over the no-redundancy-control baseline. Second, redundancy-aware reranking is most beneficial when the retrieved context is consumed in extractive settings, while LLM generation naturally reduces redundancy in abstractive settings. Third, the QMMR-pure strategy yields the largest redundancy reductions on the news datasets in the extractive setting, the Classical MMR strategy offers the most stable quality-redundancy trade-off, and the QMMR-inspired strategy provides the most practical quantum-grounded option at $\mathcal{O}(N \cdot K)$ similarity evaluations, although in our experiments it offers no clear gain over the Classical MMR strategy.

Future work will explore several directions. First, a controlled study that isolates each ingredient of the quantum formulations (squared similarity, mean aggregation, dimensionality reduction and shot noise) is needed to establish which of them, if any, accounts for the observed differences. On the generation side, domain-adapted or retrieval-augmented LLMs could further close the gap with fine-tuned systems. On the quantum side, fault-tolerant hardware could make QMMR-inspired especially attractive: since the redundancy term $\langle\psi_i|\rho_{\mathcal{S}}|\psi_i\rangle$ is itself a SWAP test between $\rho_\mathcal{S}$ and $|\psi_i\rangle$, density matrices could be prepared via qRAM and evaluated directly at $\mathcal{O}(\log d)$, preserving the $\mathcal{O}(N \cdot K)$ selection complexity while eliminating the classical quadratic cost. Finally, the proposed $\mathcal{H}$ metric should be validated through human evaluation to better relate automated redundancy scores to perceived summary quality.

\section*{Limitations}\label{sec:limitations}
This work has several limitations. First, the quantum-compatible variants are evaluated through simulation rather than on real quantum hardware, so their practical behaviour under current device noise, connectivity constraints, and execution costs remains to be validated. Second, although the experiments cover six datasets from different domains, all evaluations are conducted in English and rely on the available dataset structure; extending the analysis to multilingual and low-resource settings may reveal different behaviour. Third, the abstractive setting depends on a single LLM and prompt design, which may influence how much redundancy is removed during generation. Fourth, all strategies are compared at a single trade-off value ($\lambda = 0.6$), selected with Classical MMR, and without significance testing, so small differences between them should not be over-interpreted. Finally, our evaluation focuses on automatic quality and redundancy metrics; human evaluation would be needed to better assess factual consistency, coherence, and user-perceived usefulness.

\begin{comment}
\begin{credits}
\subsubsection{\ackname} Project PID2024-160791OB-I00 funded by MICIU/AEI/10.13039/5011000
11033 and by FEDER, UE.

\subsubsection{\discintname}
The authors have no competing interests to declare that are relevant to the content of this article.
\end{credits}
\end{comment}

\begin{credits}
\subsubsection{\ackname} 
%A bold run-in heading in small font size at the end of the paper is used for general acknowledgments, for example: This study was funded by X (grant number Y).
This research work is funded by the Spanish Government, through project “Mecánica cuántica para la comprensión y generación del lenguaje” (QUMLAUDE) with reference PID2024-160791OB-I00, funded by MICIU/AEI/10.13039/501100011033 and by FEDER, UE, and project “SAFEWORDS: Language Anonymization with Ethical and Legal Safeguards through NLP” (AIA2025-163322-C63) funded by Ministry of Science, Innovation and Universities of the Spanish Government. Moreover, Mónica Sánchez-Bellido has been supported by the CIACIF grant (CIACIF/2026/162) from the Generalitat Valenciana.

\end{credits}

\bibliographystyle{splncs04}
\bibliography{custom}
\newpage

\appendix
\section{Prompt Templates}\label{ap:prompts}
Abstractive summaries are generated with the user prompt below, where [CONTEXT] is the concatenation of the $K$ selected passages, [MAX\_WORDS] is the word budget $W$ and [TOPIC] is the query.

\begin{quote}
\small\ttfamily
CONTEXT: [CONTEXT]\\
Summarize the context on the topic clearly and concisely. The maximum number of words allowed in the answer is [MAX\_WORDS]. You should read the chat history's content before answer the question. You can directly copy part of the above snippets as part of your answer. Do not add any personal reasoning, assumptions, or explanations. Include all relevant information from the context, even if it means going over the word limit. If the answer is not in the context, return an empty string. Output only the answer, with no introduction or preamble. The topic is: [TOPIC]
\end{quote}

For BioASQ, the first instruction reads ``Reply to the question clearly and concisely'' and the last one ``The question is: [QUESTION]''. For SPACE, the first instruction reads ``Summarize the reviews on CONTEXT on the topic clearly and concisely''. Each dataset also uses the system prompt in Table~\ref{tab:system_prompts}.

\begin{table}[ht]
\centering
\caption{System prompts used for abstractive generation.}
\label{tab:system_prompts}
\small
\begin{tabular}{l>{\raggedright\arraybackslash}p{8cm}}
\toprule
\textbf{Dataset} & \textbf{System prompt} \\
\midrule
BioASQ & You are a biomedical QA assistant. Follow the user constraints exactly. \\
SPACE & You are an opinion summarization assistant specializing in hotel reviews. Follow the user constraints exactly. \\
DUC 2006, DUC 2007 & You are a news summarization assistant producing detailed multi-document summaries. Follow the user constraints exactly. \\
Multi-XScience & You are a scientific writing assistant specializing in related work summaries. Follow the user constraints exactly. \\
QMDSCNN & You are a news summarization assistant. Follow the user constraints exactly. \\
\bottomrule
\end{tabular}
\end{table}

\section{Selection of the MMR Trade-off Parameter}\label{ap:lambda}
The MMR trade-off parameter $\lambda$ was selected on a held-out validation set using Classical MMR in extractive mode, maximising $\mathcal{H}^{sem}_{\mathcal{C}}$, which directly reflects the reranker's quality-redundancy balance prior to LLM generation. Extractive evaluation was preferred here to isolate the reranking effect from LLM variability. Table~\ref{tab:lambda_selection} reports the results.

\begin{table}[ht]
\centering
\caption{Quality-redundancy balance under Classical MMR with extractive summaries across datasets and $\lambda$ values on the validation set. Bold indicates the best $\lambda$ per dataset. $\lambda{=}1.0$ is equivalent to not using MMR.}
\label{tab:lambda_selection}
\small
\begin{tabular}{llcccc}
\toprule
\textbf{Dataset} & $\lambda$ & $\mathcal{H}^{lex}_{\mathcal{C}}$ & $\mathcal{H}^{sem}_{\mathcal{C}}$ & $\mathcal{H}^{lex}_{\mathcal{S}}$ & $\mathcal{H}^{sem}_{\mathcal{S}}$ \\
\midrule
\multirow{3}{*}{BioASQ}
  & \textbf{0.6} & \textbf{0.64} & \textbf{0.56} & \textbf{0.68} & \textbf{0.61} \\
  & 0.8 & 0.64 & 0.50 & 0.68 & 0.56 \\
  & 1.0 & 0.63 & 0.43 & 0.67 & 0.51 \\
\cmidrule(lr){1-6}
\multirow{3}{*}{SPACE}
  & \textbf{0.6} & \textbf{0.70} & \textbf{0.64} & \textbf{0.71} & \textbf{0.64} \\
  & 0.8 & 0.70 & 0.58 & 0.70 & 0.58 \\
  & 1.0 & 0.68 & 0.51 & 0.69 & 0.53 \\
\cmidrule(lr){1-6}
\multirow{3}{*}{DUC 2007}
  & \textbf{0.6} & \textbf{0.70} & \textbf{0.69} & \textbf{0.71} & \textbf{0.69} \\
  & 0.8 & 0.70 & 0.66 & 0.71 & 0.67 \\
  & 1.0 & 0.68 & 0.59 & 0.70 & 0.61 \\
\cmidrule(lr){1-6}
\multirow{3}{*}{DUC 2006}
  & \textbf{0.6} & \textbf{0.70} & \textbf{0.67} & \textbf{0.71} & \textbf{0.67} \\
  & 0.8 & 0.68 & 0.62 & 0.71 & 0.64 \\
  & 1.0 & 0.66 & 0.59 & 0.70 & 0.61 \\
\cmidrule(lr){1-6}
\multirow{3}{*}{Multi-XScience}
  & \textbf{0.6} & \textbf{0.61} & \textbf{0.60} & \textbf{0.63} & \textbf{0.61} \\
  & 0.8 & 0.61 & 0.59 & 0.62 & 0.60 \\
  & 1.0 & 0.61 & 0.56 & 0.62 & 0.58 \\
\cmidrule(lr){1-6}
\multirow{3}{*}{QMDSCNN}
  & \textbf{0.6} & \textbf{0.62} & \textbf{0.61} & \textbf{0.65} & \textbf{0.63} \\
  & 0.8 & 0.62 & 0.58 & 0.65 & 0.61 \\
  & 1.0 & 0.61 & 0.53 & 0.65 & 0.58 \\
\bottomrule
\end{tabular}
\end{table}

\section{Computational Complexity}\label{ap:complexity}
Table~\ref{tab:complexity} summarises the computational complexity of the selection step of each strategy.

\vspace{-2em}

\begin{table}[h!]
\centering
\caption{Computational complexity of the selection step. $N$ is the number of candidate passages, $K$ the number of passages to select and $d$ the embedding dimension. The SWAP test acts on $\mathcal{O}(\log d)$ qubits, but state preparation dominates its cost.}
\label{tab:complexity}
\small
\begin{tabular}{lcc}
\toprule
\textbf{Reranking strategy} & \textbf{Similarity evaluations} & \textbf{Cost with dimension $d$} \\
\midrule
No-MMR & $\mathcal{O}(N)$ & $\mathcal{O}(N \cdot d)$ \\
\addlinespace[4pt]
\makecell[l]{Classical MMR\\(as originally formulated)} & $\mathcal{O}(N \cdot K^2)$ & $\mathcal{O}(N \cdot K^2 \cdot d)$ \\
\addlinespace[4pt]
\makecell[l]{QMMR-pure\\(SWAP test)} & $\mathcal{O}(N \cdot K^2)$ & $\mathcal{O}(N \cdot K^2 \cdot d)$ \\
\addlinespace[4pt]
\makecell[l]{QMMR-inspired\\(density matrix)} & $\mathcal{O}(N \cdot K)$ & $\mathcal{O}(N \cdot K \cdot d^2)$ \\
\bottomrule
\end{tabular}
\end{table}

\end{document}